\documentclass{article}
\usepackage{arydshln}
\usepackage[font=small,labelfont=bf,tableposition=top]{caption}
\usepackage{hyperref}
\usepackage{boldline}
\usepackage{color,colortbl}
\usepackage{bigstrut}
\usepackage[ruled]{algorithm2e}
\usepackage{amsmath,amsfonts,amssymb}
\usepackage{amsmath}
\usepackage{amsthm}
\usepackage{array}
\usepackage{algorithmic}
\usepackage{balance}
\usepackage{blindtext}
\usepackage{booktabs}
\usepackage{caption}
\usepackage{hyperref}
\usepackage[noabbrev]{cleveref}
\usepackage{cite}
\usepackage{comment}
\usepackage{enumitem}
\usepackage{eqparbox}
\usepackage{fancybox}
\usepackage{fancyvrb}
\usepackage{framed}
\usepackage{graphicx}
\usepackage{ifthen}
\usepackage{listings}
\usepackage{mathrsfs}
\usepackage{mdwmath}
\usepackage{mdwtab}
\usepackage{multirow}
\usepackage{pifont}
\usepackage{stfloats}
\usepackage{textcomp}
\usepackage{times}
\usepackage{url}
\usepackage{xspace}
\usepackage[normalem]{ulem}
\usepackage[framemethod=TikZ]{mdframed}
\usepackage{caption}
\usepackage{subcaption}
\usepackage{tabularx}
\usepackage[switch]{lineno}

\usepackage{titlesec}

\usepackage{tcolorbox}
\tcbuselibrary{listings,skins}

\usepackage{mathtools}
\usepackage{blindtext}
\usepackage{lstautogobble}

\usepackage[utf8]{inputenc}
\usepackage[T1]{fontenc}
\usepackage{hyperref}
\usepackage{url}
\usepackage{booktabs}
\usepackage{amsfonts}
\usepackage{nicefrac}
\usepackage{microtype}
\usepackage{xcolor}

\newcommand\blue[1]{\textcolor[rgb]{0.00,0.00,1.00}{{#1}}}

\definecolor{blueish}{RGB}{252, 252, 255}
\definecolor{greenish}{RGB}{252, 255, 252}
\definecolor{redish}{RGB}{255, 250, 250}

\definecolor{gray05}{gray}{0.95}
\definecolor{gray08}{gray}{0.92}
\definecolor{gray10}{gray}{0.90}
\definecolor{gray12}{gray}{0.88}
\definecolor{gray15}{gray}{0.85}
\definecolor{gray18}{gray}{0.82}
\definecolor{gray20}{gray}{0.80}
\definecolor{gray25}{gray}{0.75}
\definecolor{gray30}{gray}{0.70}
\definecolor{gray35}{gray}{0.65}
\definecolor{gray40}{gray}{0.60}
\definecolor{gray45}{gray}{0.55}
\definecolor{gray50}{gray}{0.50}
\definecolor{gray55}{gray}{0.45}
\definecolor{gray60}{gray}{0.40}
\definecolor{gray65}{gray}{0.35}
\definecolor{gray70}{gray}{0.30}
\definecolor{gray75}{gray}{0.25}
\definecolor{gray80}{gray}{0.20}
\definecolor{gray85}{gray}{0.15}
\definecolor{gray90}{gray}{0.10}
\definecolor{gray95}{gray}{0.05}

\definecolor{fstarid}{rgb}{0.28,0.07,0.07}

\definecolor{addition}{rgb}{0,0.1,0.5}
\definecolor{dkblue}{rgb}{0,0.0,0.7}
\definecolor{dkgreen}{rgb}{0,0.4,0}
\definecolor{dkred}{rgb}{0.6,0,0}
\definecolor{dkpurple}{rgb}{0.55,0,0.75}
\definecolor{purple}{rgb}{0.69,0,.87}
\definecolor{olive}{rgb}{0.4, 0.4, 0.0}
\definecolor{teal}{rgb}{0.0,0.4,0.4}
\definecolor{azure}{rgb}{0.0, 0.5, 1.0}
\definecolor{gray}{rgb}{0.5, 0.5, 0.5}
\definecolor{dkgrey}{rgb}{0.2, 0.2, 0.2}
\definecolor{lilac}{rgb}{0.70, 0.04, 0.08}
\definecolor{applegreen}{rgb}{0.55, 0.71, 0.0}

\definecolor{step1}{HTML}{CC0066}
\definecolor{step2}{HTML}{CC6600}
\definecolor{step3}{HTML}{440077}
\definecolor{step4}{HTML}{007700}
\definecolor{step5}{HTML}{0000FF}

\DeclareGraphicsExtensions{.pdf,.jpeg,.png}
\graphicspath{{images/}}

\titlespacing\section{0pt}{8pt plus 4pt minus 2pt}{4pt plus 2pt minus 2pt}

\newcommand{\rom}[1]{\uppercase\expandafter{\romannumeral #1\relax}}

\theoremstyle{plain}

\theoremstyle{definition}

\crefname{assumption}{Assumption}{Assumptions}
\Crefname{assumption}{Assumption}{Assumptions}

\newcommand{\varname}[1]{{\small\texttt{#1}}\xspace}

\definecolor{gray50}{gray}{.5}
\definecolor{gray40}{gray}{.6}
\definecolor{gray30}{gray}{.7}
\definecolor{gray20}{gray}{.8}
\definecolor{gray10}{gray}{.9}
\definecolor{gray05}{gray}{.95}
\definecolor{gray01}{gray}{.97}

\newlength\Linewidth
\def\findlength{\setlength\Linewidth\linewidth
\addtolength\Linewidth{-4\fboxrule}
\addtolength\Linewidth{-3\fboxsep}
}
\newenvironment{examplebox}{\par\begingroup
  \setlength{\fboxsep}{3pt}\findlength
  \setbox0=\vbox\bgroup\noindent
  \hsize=0.90\linewidth
  \begin{minipage}{0.90\linewidth}\normalsize}
    {\end{minipage}\egroup
    \textcolor{gray20}{\fboxsep1.2pt\fbox
     {\fboxsep5pt\colorbox{gray05}{\normalcolor\box0}}}
    \endgroup\par\noindent
    \normalcolor\ignorespacesafterend}

\usetikzlibrary{shadows}
\usepackage{graphics}
\newmdenv[
    tikzsetting= {fill=blueish},
    skipabove=0.33em,
    skipbelow=0.33em,
    linewidth=1pt,
    innerleftmargin=4pt,
    innerrightmargin=4pt,
    innertopmargin=2pt,
    innerbottommargin=2pt,
    linecolor=gray95,
    roundcorner=2pt,
    shadow=true,
    shadowsize=4pt,
    shadowcolor=gray95
]{questionbox}

\newmdenv[
    tikzsetting= {fill=greenish},
    skipabove=0.33em,
    skipbelow=0.33em,
    linewidth=1pt,
    innerleftmargin=4pt,
    innerrightmargin=4pt,
    innertopmargin=2pt,
    innerbottommargin=2pt,
    linecolor=gray95,
    roundcorner=2pt,
    shadow=true,
    shadowsize=4pt,
    shadowcolor=gray95
]{answerbox}

\newmdenv[
    skipabove=0.33em,
    skipbelow=0.33em,
    innerleftmargin=4pt,
    innerrightmargin=4pt,
    innertopmargin=2pt,
    innerbottommargin=2pt,
]{lessonbox}

\usepackage{tikz}

\newenvironment{lesson}
{
    \begin{lessonbox}
}
{\end{lessonbox}}

\newenvironment{result}
{\begin{answerbox}}
{\end{answerbox}}

\newenvironment{question}
{\begin{questionbox}}
{\end{questionbox}}

\definecolor{javared}{rgb}{0.6,0,0}
\definecolor{javagreen}{rgb}{0.25,0.5,0.35}
\definecolor{javapurple}{rgb}{0.5,0,0.35}
\definecolor{javadocblue}{rgb}{0.25,0.35,0.75}

\lstdefinestyle{basejava}{
  language=java,
  showstringspaces=false,
  basicstyle=\scriptsize\ttfamily,
  keywordstyle=\bfseries\color{javapurple},
  commentstyle=\itshape\blue,
  identifierstyle=\blue,
  frame=none,
  backgroundcolor=\color{white},
}

\lstdefinestyle{CustomJava}{
  belowcaptionskip=\baselineskip,
  breaklines=true,
  xleftmargin=\parindent,
  language=java,
  showstringspaces=false,
  basicstyle=\scriptsize\ttfamily,
  keywordstyle=\bfseries\color{javapurple},
  commentstyle=\itshape\blue,
  identifierstyle=\blue,
  belowskip=1pt,
  frame=shadowbox,
  backgroundcolor=\color{gray01},
  gobble=0
}

\newtcblisting{mylisting}[2][]{
    arc=3mm,
    listing only,
    listing style=codit,
    title=#2,
    #1
    }

\newenvironment{response}
{\color{blue}}
{\color{black}}

\xspace%

\newcommand{\Comment}[1]{}

\newcommand{\tick}{\ding{51}}

\newtcbox{\inlinebox}[1][]{enhanced,
 box align=base,
 nobeforeafter,
 colback=blueish,
 size=small,
 left=0pt,
 right=0pt,
 boxsep=2pt,
 #1}

\newcommand{\lessons}[1]{
    {\footnotesize
    \begin{lesson}
        \tick~#1
    \end{lesson}}
    \vspace{-4pt}
}

\newcommand{\RQ}[2]{%
    {
    \footnotesize
    \vspace{.3em}
    \begin{question}
        \label{rq-#1}
        \noindent\textbf{{RQ{#1}.~#2}}
    \end{question}}
    \vspace{-4pt}
}

\renewcommand{\cref}[1]{\Cref{#1}}

\newcommand{\method}{\textsc{IntentMiner}}
\newcommand{\flow}{\ensuremath{\rightsquigarrow}}

\newcommand{\cdg}{\operatorname{cd}}

\definecolor{sigcall}{RGB}{31,110,190}
\definecolor{sigflow}{RGB}{20,135,85}
\definecolor{sigguard}{RGB}{205,100,10}
\definecolor{sigast}{RGB}{130,70,170}

\definecolor{kindfn}{RGB}{0,125,125}
\definecolor{kindfld}{RGB}{175,35,120}
\definecolor{kindobj}{RGB}{140,90,25}
\definecolor{rootfn}{RGB}{175,135,0}
\definecolor{rootobj}{RGB}{150,40,40}

\newcommand{\basisname}[1]{\texttt{#1}\xspace}
\newcommand{\bCallersOf}{\basisname{callers\_of}}
\newcommand{\bCalleesOf}{\basisname{callees\_of}}
\newcommand{\bUpstream}{\basisname{path\_to}}
\newcommand{\bDownstream}{\basisname{path\_from}}
\newcommand{\bDispatchSlot}{\basisname{dispatch\_slot}}
\newcommand{\bFieldFamily}{\basisname{field\_family}}
\newcommand{\bObjectFamily}{\basisname{object\_family}}
\newcommand{\bUncheckedReturn}{\basisname{unchecked\_return}}
\newcommand{\bUnguardedFlow}{\basisname{unguarded\_flow}}

\newcommand{\cg}{\to}

\usepackage{tcolorbox}

\newtcolorbox{specbox}{colback=black!3,colframe=black!35, boxrule=0.3pt,arc=1.5pt,left=5pt,right=5pt,top=3pt,bottom=3pt, before skip=3pt,after skip=3pt}

\usepackage[main, final]{neurips_2026_vericode}

\usepackage{listings}
\lstdefinestyle{latentexample}{
  language=C,
  basicstyle=\ttfamily\footnotesize,
  keywordstyle=\bfseries,
  commentstyle=\itshape,
  numbers=none,
  frame=tb,
  framesep=4pt,
  columns=fullflexible,
  keepspaces=true,
  showstringspaces=false,
  breaklines=true,
  aboveskip=0.5\baselineskip,
  belowskip=0.5\baselineskip
}
\title{Learning Latent Specifications from Structural Peers}

\author{
   Leyi Cui \\
   Carnegie Mellon University \\
   \texttt{angellc@cmu.edu} \\
   \And
   Saikat Chakraborty \\
   Microsoft Research \\
   \texttt{saikatc@microsoft.com} \\
   \AND
   Madanlal Musuvathi \\
  Microsoft Research \\
   \texttt{madanm@microsoft.com} \\
   \And
   Sarah Fakhoury \\
   Microsoft Research \\
   \texttt{sfakhoury@microsoft.com} \\
}

\begin{document}

\maketitle

\begin{abstract}
Evaluating software correctness, from testing to formal verification, requires validating a program against a complete set of specifications, yet many codebases lack complete descriptions of their intended behavior. General properties such as memory safety rule out important classes of errors without application-specific knowledge, but functional errors can only be detected against application-specific constraints. Inferring those constraints from code alone risks enshrining existing bugs, while documentation often leaves functional contracts underspecified. We propose a neuro-symbolic approach to infer \emph{latent specifications}: constraints on intended behavior that are not documented but can be recovered by reconciling multiple sources of evidence. Our central hypothesis is that structurally related implementations within a codebase are evidence of shared invariants. Symbolic program analysis identifies groups of such structural peers and  LLM agents then reconcile evidence from the peers, documentation, and domain knowledge to infer candidate specifications and to decide whether differences between implementations are legitimate variation or deviations from intent (i.e. bugs). We evaluate the specifications our approach infers and assess their correctness using bug-detection as a proxy task. On a fixed checkout of \texttt{wolfSSH}, it recalls 5/5 CVEs and 72.8\% of defects fixed upstream after the pin (513 of 705), compared with 4/5 CVEs and 47.2\% (333 of 705) for an unstructured LLM baseline given the same code scope.
\end{abstract}

\section{Introduction}
\label{sec:intro}
Automated testing and verification depend on specifications that capture intended behavior, yet existing software often lacks explicit descriptions of its internal correctness specifications. Documentations, such as RFCs or API references, describe interfaces and protocols but leave many implementation-specific constraints unstated. Furthermore, inferring these constraints from an implementation in isolation risks treating its defects as intended behavior~\citep{ioannidis2026,lahiri2026nfv}. We present \method, a neuro-symbolic approach to infer \emph{latent specifications}: undocumented natural language constraints on intended behavior supported by multiple sources of evidence. Building on rich prior works that exploits behavioral regularities to identify likely defects in code~\citep{engler2001deviant,min2015juxta}, our central hypothesis is that program elements occupying related structural roles, which we call \emph{peers}, provide evidence of shared specifications.  Where prior work uses frequency to determine correctness, \method\ uses structure only to select evidence, and leaves correctness to be argued from the evidence itself. Our approach uses symbolic tools to produce potential peer groups which may implement a shared intended specification. These peer groups are then used as context to a specification inference LLM agent which infers a common latent specification, extracting evidence from code, tests, and documentation. This enables implementation-specific inference from small peer groups within a single codebase, without requiring independent implementations, or a large number of peers from which to draw statistical patterns, as in prior work.

\begin{figure}[t]
\centering
\setlength{\parskip}{0pt}
\setlength{\abovecaptionskip}{3pt}
\setlength{\belowcaptionskip}{0pt}
\lstset{
  style=latentexample,
  basicstyle=\ttfamily\scriptsize,
  aboveskip=2pt,
  belowskip=2pt,
  framesep=2pt
}

\begin{minipage}[t]{0.48\linewidth}
\footnotesize\textbf{Read handler}
\begin{lstlisting}
int start_read(Session *s) {
  s->active = true;
  int rc = prepare_read(s);
  if (rc < 0) s->active = false;
  return rc;
}
\end{lstlisting}
\end{minipage}\hfill
\begin{minipage}[t]{0.48\linewidth}
\footnotesize\textbf{Write handler}
\begin{lstlisting}
int start_write(Session *s) {
  s->active = true;
  return prepare_write(s);
}
\end{lstlisting}
\end{minipage}
\par\vspace{1pt}
\begin{minipage}{\linewidth}
\footnotesize\textbf{Shared dispatch context}
\begin{lstlisting}
StartFn handlers[] = {start_read, start_write};

int dispatch(Session *s, unsigned op) {
  if (op >= sizeof handlers / sizeof *handlers) return INVALID;
  if (s->active) return BUSY;
  return handlers[op](s);
}
\end{lstlisting}
\end{minipage}
\par\vspace{1pt}
\setlength{\fboxsep}{3pt}
\fbox{\parbox{\dimexpr\linewidth-2\fboxsep-2\fboxrule\relax}{
\footnotesize\textbf{Latent specification:} If a start handler returns an error with no operation pending, \texttt{active} must be false on return.
}}
\caption{Example of latent specification from a shared dispatcher.}
\vspace{-6mm}
\label{fig:latent-dispatch}
\end{figure}

Figure~\ref{fig:latent-dispatch} illustrates the context \method\ gathers with symbolic tools and the latent specification it would infer. Negative return values indicate failure. Two handlers share a dispatch table, and the dispatcher rejects new operations while the session is active. On failure, \texttt{start\_read} clears \texttt{active}, whereas \texttt{start\_write} has no explicit reset. If \texttt{prepare\_write} leaves the flag set with no operation pending, subsequent operations are blocked. The inferred latent specification connects this local difference to a requirement across functions: a failed start must leave an otherwise idle session available for reuse.  \texttt{prepare\_write} might satisfy the latent specification if it implements the correct clean up logic, however, this context must be explicitly gathered to determine if it violates the intended specification or not. An unstructured agent may recover the same latent specification, but must identify these relationships itself, scanning for the handlers wherever they are defined and inferring that they are peers. \method\ supplies this peer context systematically so that LLM can reason over relevant code.

Implementation-specific constraints on state transitions, ownership, or interactions across components may require additional modeling before they can be expressed as executable assertions or formal contracts. We focus on the context needed to infer latent specifications and leave formalization of recovered specifications to future work. \textbf{Our contributions include:} 1) A method combining symbolic peer discovery with LLM-based evidence reconciliation to recover implementation-specific natural language specifications and distinguish bugs as violations from legitimate variation. 2) A human-reviewed characterization of inferred specification categories (RQ1). 3) An evaluation using CVEs and bugs fixed upstream after the evaluated wolfSSH checkout as a \emph{proxy} for specification correctness (RQ2): a specification that is both correct and violated should coincide with a real defect. \method\ recovers specifications that local-function-analysis cannot infer, including one that catches a critical dispatcher-spanning authentication bypass bug that an unstructured LLM baseline, given the same code scope, misses entirely.

\section{Related Work}
\label{sec:related}
\textbf{Specification Mining and Inconsistency Detection.} Daikon infers invariants from executions~\citep{ernst2007daikon}, while temporal specification miners recover API protocols from traces or error-handling paths~\citep{ammons2002mining,weimer2005temporal,livshits2005dynamine}. Engler et al.\ infer programmer beliefs and cross-check them for contradictions~\citep{engler2001deviant}; subsequent work develops probabilistic inference~\citep{kremenek2006uncertainty}, frequent-pattern mining~\citep{li2005prminer}, and cross-checking across code locations~\citep{dillig2007inconsistency} or API uses~\citep{yun2016apisan}. Related detectors target reference-counting errors~\citep{tan2021refcount} or learn bug patterns~\citep{pradel2018deepbugs}. Juxta cross-checks file systems implementing a common interface~\citep{min2015juxta}. Rather than requiring multiple implementations of a common interface, \method\ constructs peer groups from structural relations within a codebase, including peers without a shared declared interface. Code property graphs were introduced for vulnerability-pattern queries~\citep{yamaguchi2014cpg}; \method\ uses them to select the code over which specifications are inferred.

\textbf{LLM-Based Specification Inference.} LLMs generate postconditions from natural-language intent~\citep{endres2024postcond}, class invariants~\citep{sun2025classinvgen}, and verified code or proofs in verification-aware languages~\citep{misu2024dafny,yang2025autoverus}. SpecGen, KBSpec, and AutoReSpec are Java JML specification generation approaches that use verifier feedback to refine formal specifications~\citep{ma2025specgen,kbspec2026,ayon2026autorespec}. Verus-SpecGym evaluates specification faithfulness using executable checks and adversarial cases, identifying omitted assumptions and under- or over-constrained outputs~\citep{agarwal2026verusspecgym}. SpecRover extracts natural-language descriptions of intended behavior during repository search for issue-driven repair~\citep{ruan2025specrover}. Similarly, \method\ infers natural-language specifications. Unlike approaches guided by explicitly provided intent or issue reports, \method\ leverages structural relationships within a codebase to infer specifications without requiring a predefined description of intended behavior. We evaluate their alignment with intended behavior indirectly through their ability in catching bugs.

\textbf{LLM-Based Program Analysis and Bug Detection.} LLift combines static analysis with LLM reasoning about use-before-initialization~\citep{li2024llift}. IRIS and SemTaint infer taint specifications for downstream static analysis~\citep{li2025iris,ghebremichael2026semtaint}. LLMDFA synthesizes data-flow analysis components and uses external tools to validate path feasibility~\citep{wang2024llmdfa}; RepoAudit performs demand-driven repository exploration with data-flow reasoning and report validation~\citep{guo2025repoaudit} but only targets three classes of memory safety bugs. These systems leverage cross-function context, while \method\ recovers application-specific specifications against which code is assessed and is not limited to memory safety bugs. SpecAuditor~\citep{lin2026specauditor} extracts audit specifications from historical bug-fix patches, generalizes them to semantically related code entities using documentation, and applies them to LLM-guided bug detection. In contrast, \method\ infers specifications from structural peers within a single code checkout, without access to historical bug fixes. RFCAudit grounds functional checks in RFC~\citep{zheng2025rfcaudit}. \method\ also uses documentation, but treats it as partial evidence, since documentation may be missing, incomplete, or inaccurate: treating it as ground truth can mislead correctness assessments.

\section{Methodology}
\label{sec:method}

\method\ analyzes a program from its source, documents, and model knowledge. It returns inferred \emph{latent specifications} as well as \emph{candidate bugs} identified as places where the program implementation deviates from the inferred specifications. The pipeline has three stages: 1) a symbolic \emph{sibling grouping} stage (\cref{sec:method:grouping}) uses the program's structure to identify elements that are likely to enforce the same property 2) \emph{Specification learning} (\cref{sec:method:synthesis}) then infers latent specifications that a group of program elements should jointly satisfy, and 3) \emph{bug finding} (\cref{sec:method:bugfinding}) identifies candidate bugs by looking at the code that fails to satisfy its specifications.

\begin{figure}[t]
  \includegraphics[width=\linewidth]{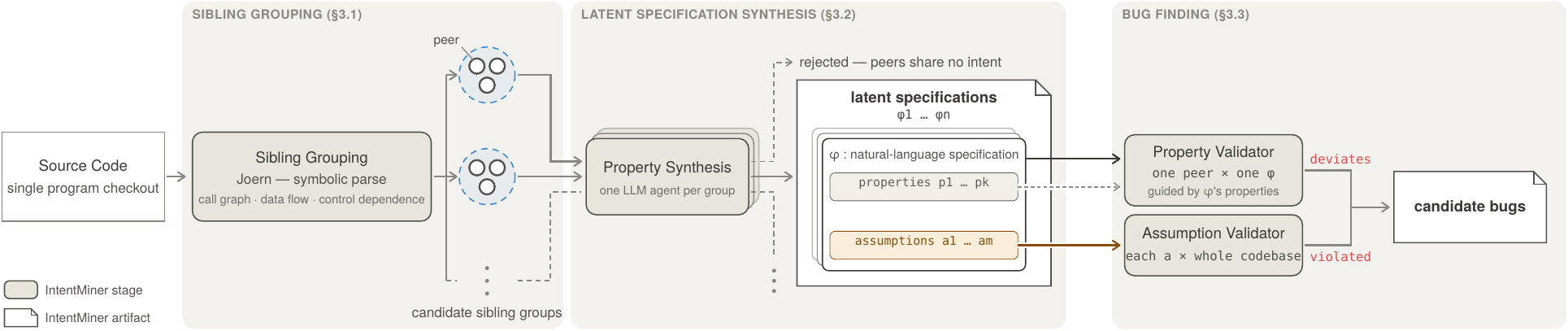}
  \caption{Overview of the \method\ pipeline.}
  \label{fig:sbf}
  \vspace{-6mm}
\end{figure}

\subsection{Stage One: Structural Peer Grouping}
\label{sec:method:grouping}
The first step leverages symbolic program analysis tools to extract candidate sets of program elements, \emph{peers}, expected to satisfy the same latent specification. \method\ extracts the call graph ($\cg$), intraprocedural data flow ($\flow$), and control dependence ($\cdg$) with Joern~\citep{yamaguchi2014cpg} and applies a fixed set of deterministic rules, the \emph{bases} (\cref{tab:bases}). Each basis yields a group $G=(\mathrm{basis},R,\Pi,M)$: the \emph{root} $R$ is the shared referent the peers relate to (a function, or a constant such as a state flag); the \emph{peers} $\Pi$, with $|\Pi|\ge2$, are the elements hypothesized to share a specification; and the \emph{members} $M$ are the functions the synthesis agent reads, which are the peers themselves when the peers are functions and the functions that access them when the peers are struct fields. To reduce redundant analysis, we merge near-duplicate peer groups when one group's members are a subset of another's and their Jaccard similarity is at least 0.9, keeping the larger one.

\textbf{Call-graph peer groups.} Call-graph extracted peers are functions in the same call-graph relation to $R$: \bCallersOf (direct callers of $R$), \bCalleesOf (functions $R$ directly calls, e.g., the handlers a dispatcher invokes), \bUpstream and \bDownstream (functions exactly $k$ hops before or after $R$), and \bDispatchSlot (functions bound to one slot of a function-pointer table, e.g., backend implementations of one interface). \bCallersOf and \bUpstream also accept a constant as root, grouping the functions that test or set one state flag or enum value.

Each call-graph group has a \emph{value-flow refinement} that keeps only the peers carrying a value to or from $R$, computed by joining Joern's intraprocedural flows along the call graph rather than by whole-program taint analysis, which does not scale to thousands of groups.   The refined group restricts the peers to those that handle the shared value, which permits specifications about that value to be stated precisely. The coarse group is retained because the refinement excludes any peer that neither receives nor forwards the value and a peer whose defect is precisely this omission is comparable to its siblings only in the coarse group.

\textbf{Data-flow peer groups.} Data-flow extracted peers are struct fields rather than functions, grouped by where their values flow. \bFieldFamily groups fields of one struct whose values reach the same callee, such as \texttt{user} and \texttt{passwd} passed to one authentication routine, or a \texttt{buffer} and the \texttt{length} passed beside it. \bObjectFamily groups parallel sub-objects (fields of struct type) of one parent whose leaf fields reach the same callee, such as curl's origin \texttt{host} and its proxy twin \texttt{conn\_to\_host}, which one cleanup routine must both release. Data-flow bases group struct fields rather than functions. From a field peer group the agent infers a specification on how sibling fields of one struct are treated together, and a potential deviation is a single function that handles one field and omits its sibling on the same path.

\textbf{Rule-based peer groups.} Call-graph and data-flow bases hypothesize only that the peers share \emph{some} specification. Rule-based bases additionally hypothesize the specification itself, instantiating rule templates from prior work~\citep{engler2001deviant,yun2016apisan}: \bUncheckedReturn partitions the callers of $R$ by whether they act on its return status, and \bUnguardedFlow partitions the functions that route a value to $R$ by whether they apply a guard the others share. The partition forms the group and marks the minority as suspect. Prior work reports any deviated minority as bug; \method\ passes the group to LLM agents, which infer the specification from the members' code and judges each member against it, so a bug is reported only if a spec is violated.

\begin{table}[t]
  \caption{Representative bases, grouped by family (\cref{sec:method:grouping}); value-flow refinements of the call-graph bases are omitted for space. Each row gives the candidate peer set $\Pi$ a basis gathers and its grouping hypothesis. $R$ is the group's root; $f$ ranges over functions, $v$ over values, $u$ over the leaf fields $\mathrm{fld}(S)$ of a struct $S$, and $o$ over the sub-objects $\mathrm{sub}(P)$ of a parent struct $P$. $f \to R$: $f$ calls $R$; $f \to^{k} R$: the shortest call chain from $f$ to $R$ has $k$ hops; $v \flow R$: $v$ reaches an argument of a call to $R$; $\mathrm{fld}(o) \flow R$ abbreviates $\exists u \in \mathrm{fld}(o).\ u \flow R$.}
  \label{tab:bases}
  \centering
  \footnotesize
  \setlength{\tabcolsep}{4pt}
  \captionsetup{skip=10pt}
  \renewcommand{\arraystretch}{1.1}
  \begin{tabularx}{\textwidth}{@{}l>{\raggedright\arraybackslash}p{0.27\textwidth}>{\raggedright\arraybackslash}X@{}}
    \toprule
    Basis & Candidate peer set $\Pi$ & Grouping hypothesis \\
    \midrule
    \multicolumn{3}{@{}l}{\textbf{Call-Graph Peers}} \\
    \bCallersOf & $\{f : f \to R\}$ & callers of $R$ satisfy $R$'s calling protocol \\
    \bCalleesOf & $\{f : R \to f\}$ & functions dispatched by $R$ satisfy a common contract \\
    \bUpstream & $\{f : f \to^{k} R\}$ & functions $k$ hops before $R$ satisfy $R$'s upstream protocol \\
    \bDownstream & $\{f : R \to^{k} f\}$ & functions $k$ hops after $R$ satisfy $R$'s downstream protocol \\
    \bDispatchSlot & $\{f : f \text{ bound to slot } R\}$ & implementations of one slot satisfy its interface contract \\
    \midrule
    \multicolumn{3}{@{}l}{\textbf{Data-Flow Peers}} \\
    \bFieldFamily & $\{u \in \mathrm{fld}(S) : u \flow R\}$ & fields of $S$ reaching the same callee are handled alike \\
    \bObjectFamily & $\{o \in \mathrm{sub}(P) : \mathrm{fld}(o) \flow R\}$ & sub-objects of $P$ whose fields reach the same callee \\
    \midrule
    \multicolumn{3}{@{}l}{\textbf{Rule-Based Peers}} \\
    \bUnguardedFlow & $\{f : v \flow R \text{ in } f\}$, split on $v$ & the guard the majority applies to $v$ before $R$ is required \\
    \bUncheckedReturn & $\{f : f \to R\}$, split by $R$'s return & $R$'s return status must be checked before its effect is used \\
    \bottomrule
  \end{tabularx}
  \vspace{-6mm}
\end{table}

\subsection{Stage Two: Latent Specification Synthesis}
\label{sec:method:synthesis}

After candidate peer groups have been symbolically detected, the next stage involves an agent designed to infer latent specifications from each peer grouping. The inference agent processes each candidate peer group $G=(\mathrm{basis},R,\Pi,M)$ with access to the whole codebase and context of the grouping bases. For each member $m\in M$, the agent examines its behavior and its relation to the root $R$, such as the calling context or the flow from a field to $R$. It either rejects groups that don't share a common specification, such as a \bCalleesOf\ group of unrelated sequential function calls, or produces the following artifacts for one or more shared latent specification:

1) \emph{A latent specification $\varphi$:} a high level natural-language sentence stating the intended specification shared by all valid peers in the group. The agent infers $\varphi$ from peer implementations, tests, comments, documentation, and domain knowledge, and note its \emph{inference source}: whether it was derived purely from peers (\emph{latent}), or from code comments, tests, or documentations (\emph{documented}), and \emph{specification type}: whether it concerns memory safety (\emph{Mem.}) or not (\emph{Non-Mem.}).

2) \emph{Properties $P_\varphi$:} a checklist of natural-language cases that break a latent specification $\varphi$ down into the concrete cases an implementation should satisfy given the latent specification.

3) \emph{Assumptions $A_\varphi$:} an assumption records an exemption that is deliberately excluded from $\varphi$ rather than silently folded into it — an exception or extra guard under which a site appears to relax the specification. Each is recorded as a hypothesis to test, anchored to the program site and stating the condition that would have to hold for the exemption to be consistent with $\varphi$. Such an exemption is a candidate weakness, and it is checked separately by another agent that analyzes the subject code-base wide; a case where the condition does not hold is a candidate bug.

The latent specification states at a high level what should hold for every member in the peer group, the properties break it into concrete, individual cases that a correct implementation should satisfy, and assumptions state what must be true for an apparent exception to be legitimate. The decomposition of properties v.s. assumptions keeps the inference agent focused on inferring the shared specification and organizing its evidence, while deferring potentially lengthy investigations of apparent deviations and their contextual justifications to the dedicated agents in the next stage.

Consider the read and write handlers in \cref{fig:latent-dispatch}, from their shared dispatch role and convergent use of \texttt{active}, the agent infers the latent specification $\varphi$: \emph{if a start handler returns an error with no operation pending, \texttt{active} must be false on return}, along which a decomposed list of properties $P_\varphi$. For the implementation to satisfy the latent specification $\varphi$, it must satisfy its properties: ($p_1$) \emph{on the error return from the prepare step, \texttt{active} is reset to false}; and ($p_2$) \emph{on every failure path after \texttt{active} has been set, \texttt{active} is false before the handler returns}. Since neither handler guards its reset with an exemption, no assumption is generated. On the other hand, if \texttt{start\_write} instead clears \texttt{active} only \emph{unless the session is persistent}, that exemption would be recorded as an assumption $A_\varphi$: \emph{the persistent-session case cannot leave \texttt{active} true with no operation pending}.

\subsection{Stage Three: Bug Finding}
\label{sec:method:bugfinding}
\label{sec:method:checker}

Two agents then assess different ways an implementation may fail to satisfy an inferred specification.

\emph{Property Validator.} For each peer that $\varphi$ applies to, this agent uses $P_\varphi$ to guide its assessment of the peer's code implementation against $\varphi$. The agent returns \emph{upholds}, \emph{deviates} with the violating case as candidate bugs, \emph{not applicable} when a violation of $\varphi$ cannot be realistically reached, or \emph{unclear}.

\emph{Assumption validator.}\label{sec:method:assumption} Each assumption expresses a safety property stating that an exception to the inferred specification is justified only under certain conditions. The agent searches the codebase for a counterexample: a reachable path that exercises the exception without satisfying those conditions. It returns \emph{violated} with a counterexample path, \emph{holds} with evidence ruling out such paths, or \emph{unclear}.

Neither agent confirms a defect dynamically. A reported deviation may indicate either an implementation bug or an incorrect inferred specification, which cannot be distinguished from the deviation alone. We therefore use matches to real later-fixed upstream defects as indirect evidence of specification correctness in our evaluation (\Cref{subsec:exp:bugfinding}).

Revisiting \cref{fig:latent-dispatch}, the property validator checks each handler against $\varphi$, guided by its properties. \texttt{start\_read} upholds $\varphi$ as it clears \texttt{active} on the \texttt{prepare\_read} error path, satisfying $p_1$, whereas \texttt{start\_write} carries no local reset, so its verdict hinges on the callee: it upholds $\varphi$ only if \texttt{prepare\_write} already clears \texttt{active} when it fails with no operation pending, and deviates otherwise.  The validator reads into \texttt{prepare\_write} for this additional context before deciding whether \texttt{start\_write} contains a candidate bug.

\section{Evaluation}
\label{sec:eval}

\paragraph{Datasets.} We evaluate \method\ on \textbf{wolfSSH} (C),\footnote{\url{https://github.com/wolfSSL/wolfssh}} pinned to release 1.4.16 (commit \texttt{13598c7}, 27 February 2024), with roughly $35$k lines of C in its core (\texttt{src/}). We analyze the project at whole-repository scope, excluding non-product code. We construct a dataset of 5 CVEs and 705 later-fixed bugs present at that checkout, with the later-fixed bugs restricted to these analyzed functions. We select wolfSSH because it is security-critical yet small enough for whole-repository analysis, and because its defects concentrate in a single checkout, allowing one inferred specification set to be evaluated against many defects at once. Existing benchmarks emphasize fuzzing-discovered faults~\citep{arvo,cybergym}, function-level vulnerability labels~\citep{bigvul,devign,diversevul,primevul}, or individual target vulnerabilities~\citep{li2025iris}. Our dataset instead supports evaluating cross-module, application-specific obligations across multiple known defects. Appendix~\ref{app:datasets} details our dataset construction and analysis scope.

\paragraph{Baseline.} Existing specification inference and bug-detection tools (Section~\ref{sec:related}) differ from \method\ in their required inputs, supported specification types, or the kinds of vulnerabilities they intend to catch, making them not directly comparable for our evaluation objectives. We compare \method\ against an unstructured LLM bug-finding agent, to assess whether our peer-guided specification inference improves bug recovery over unstructured LLM analysis of the same codebase.

The baseline LLM agent is instructed to ``find all bugs'' in each target function. It has the flexibility to inspect all files in the codebase and spawn subagents. To ensure the baseline agents do not terminate early causing unfair comparison, we invoke one baseline agent for each of the 575 distinct functions represented in \method's sibling groups, using the same setup and source-access restrictions. Both tools' reported bugs are scored by the same LLM-as-judge.

\paragraph{Setup.} All agents in \method\ and the naive baseline use the GitHub Copilot CLI running \texttt{gpt-5.5} at \texttt{xhigh} reasoning effort, with up to $32$ agents concurrently on a dual-socket AMD EPYC 7662 (128 cores, 256 threads) with 503\,GB RAM running Ubuntu 24.04. Internet is restricted for all \method\ agents and tools used, this is to ensure agents do not cheat and check for solutions on the internet. Agents are able to use tools for file reads, shell commands, and search confined to the pinned checkout, enforced at the OS level sandbox. Both methods run under this policy and are blocked from reading the ground-truth datasets and stored evaluation output. The naive baseline is additionally blocked from reading \method\ itself, its code, prompts, and recovered specifications, so it cannot shortcut to \method's approach.

\paragraph{Metrics.} Both \method\ and the baseline report candidate bugs with the following: a \varname{root\_cause}, a \varname{file:line} location, and cited evidence. We design an LLM judge which matches findings against our dataset of ground truth known CVEs and later-fixed bugs and assigns one of five labels: \varname{ground\_truth}, \varname{new\_security\_bug}, \varname{new\_non\_security\_bug}, \varname{false\_positive}, or \varname{needs\_review}. New-bugs are not counted as true positives until confirmed by the wolfSSH maintainers. Candidate bugs with \varname{needs\_review} denotes cases where the evidence or intended behavior is insufficiently clear. For a true positive to be counted, the reported bug must match the fixed function and line range and identify the same underlying fault. One reported finding may match multiple overlapping ground-truth bugs at the same site. We report \emph{dataset recall} as the fraction of distinct ground-truth bugs matched by at least one finding. Since not all findings have been triaged by the maintainers of wolfSSH, we cannot establish confirmed precision. Instead, we report LLM-estimated precision as the fraction of all reports the LLM judge considers genuine defects, including findings not matched to ground truth and some requiring further review. These unmatched findings remain unconfirmed and do not contribute to dataset recall. \method\ reaches a dataset recall of $518/710$ ($73.0\%$), counting the $5$ ground-truth CVEs together with the later-fixed defects, versus $337/710$ ($47.5\%$) for the baseline. More results discussed in Section~\ref{subsec:exp:bugfinding}.

\section{Results}

\subsection{Specification Characterization}
\label{subsec:exp:specs}

\RQ{1}{What kinds of specifications does \method\ learn from structural peers?}

Across all sibling groups over wolfSSH's core, \method\ learns $4{,}663$ specifications. To assess the kinds of specifications \method\ learned, we use LLM as a judge~\footnote{Claude Code, \texttt{claude-opus-5}, medium effort} and later a human to validate a random sample of the specifications. Each specification is classified by its direct inferred form. A specification is a \emph{function contract} when it can be evaluated at one operation boundary (one call or return), a \emph{state invariant} when it constrains stable program states, and a \emph{temporal protocol} when its evaluation requires relating independently occurring events. Appendix~\ref{app:spec-examples} shows real example specifications that \method\ recovered on the wolfSSH run under each category.

When a specification fits multiple categories, we assign its primary label to the most general kind it expresses, rather than the narrower form in which it can be stated. When a specification genuinely spans another category, we additionally record a secondary label and mark it as compound. For example, the specification ``\textit{The daemon must drop from its startup privileges before any accepted remote session is processed.}'' can be expressed as a function precondition, but fundamentally constrains event ordering and is therefore classified as a \textit{temporal protocol}, with a secondary label of \textit{function contract}. $58.4\%$ of specifications are compound, which measures how often the single-label coding is forced. The two kinds that most often co-occur are function contract and temporal protocol ($1{,}564$ of the $2{,}722$ compound specifications), followed by state invariant with temporal protocol ($734$). Table~\ref{tab:specification-kinds} lists the breakdown of specifications and their labels.

\lessons{IntentMiner recovers specifications beyond function-level contracts: 55.1\% are temporal protocols and 12.7\% are state invariants. Moreover, 58.4\% span multiple specification categories, highlighting the complex, overlapping obligations captured by structural-peer-based inference.}
\begin{table}[t]
  \centering
  \caption{Categories of \method\ inferred specs on wolfSSH. \emph{Inference source} and \emph{specification type} are from \method\ synthesis time (\cref{sec:method:synthesis}).}
  \label{tab:specification-kinds}
  \small
  \setlength{\tabcolsep}{5pt}
  \begin{tabular}{@{}lr rr rr@{}}
    \toprule
    \textbf{Specification} & \textbf{$n$ (\%)}
      & \multicolumn{2}{c}{\textbf{Inference source}}
      & \multicolumn{2}{c}{\textbf{Specification type}} \\
    \cmidrule(lr){3-4}\cmidrule(l){5-6}
      & & \textbf{Lat.} & \textbf{Doc.}
        & \textbf{Mem.} & \textbf{Non-Mem.} \\
    \midrule
    \textbf{Function contract}   & \textbf{1{,}503 (32.2)} & \textbf{1{,}398} & \textbf{105} & \textbf{790} & \textbf{713} \\
    \quad Precondition           & 903 (19.4) & 854 & 49 & 592 & 311 \\
    \quad Postcondition          & 412 (8.8)  & 359 & 53 & 50  & 362 \\
    \quad Frame/effect condition & 40 (0.9)   & 38  & 2  & 6   & 34  \\
    \quad Ownership transfer     & 148 (3.2)  & 147 & 1  & 142 & 6   \\
    \addlinespace
    \textbf{State invariant}     & \textbf{592 (12.7)} & \textbf{545} & \textbf{47} & \textbf{249} & \textbf{343} \\
    \quad Representation inv.\    & 207 (4.4) & 189 & 18 & 103 & 104 \\
    \quad Relational inv.\       & 277 (5.9) & 250 & 27 & 45  & 232 \\
    \quad Ownership inv.\        & 108 (2.3) & 106 & 2  & 101 & 7   \\
    \addlinespace
    \textbf{Temporal protocol}   & \textbf{2{,}568 (55.1)} & \textbf{2{,}370} & \textbf{198} & \textbf{636} & \textbf{1{,}932} \\
    \quad Precedence             & 1{,}238 (26.5) & 1{,}159 & 79 & 183 & 1{,}055 \\
    \quad Response               & 338 (7.2)  & 318 & 20 & 114 & 224 \\
    \quad State persistence      & 535 (11.5) & 488 & 47 & 245 & 290 \\
    \quad Multi-stage            & 457 (9.8)  & 405 & 52 & 94  & 363 \\
    \midrule
    \textbf{Total (\%)}               & \textbf{4{,}663 (100.0)} & \textbf{4{,}313 (92.5)} & \textbf{350 (7.5)} & \textbf{1{,}675 (35.9)} & \textbf{2{,}988 (64.1)} \\
    \bottomrule
  \end{tabular}
  \vspace{-6mm}
\end{table}

\textbf{Manual validation.} To assess the labels the LLM judge assigns, one author manually classified a stratified random sample of $93$ recovered specifications ($2\%$ of the run, drawn across the three kinds and allocated within each kind in proportion to subfamily size, with at least two per subfamily), blind to the LLM-assigned category. The human reviewer agreed with the LLM-as-a-judge on $72\%$ of the sampled specifications for the assigned categories. The disagreement is almost entirely one-directional and concentrated on compound specifications where function contract and temporal protocol are heavily intertwined: instructed to record the \emph{most general} kind, the LLM agent tends to over-classify these specifications as temporal protocols, whereas the reviewer labels them by the function contract they are checked at. On specifications the judge labels \emph{function contract}, which are largely non-compound, the reviewer never disagrees. These disagreements highlight the ambiguity of assigning a single primary category to specifications that span multiple kinds. The author also reviewed the sampled specifications for semantic correctness and found all of them consistent with intended behavior to the best of their judgment. However, establishing their correctness more rigorously requires validation by the project's developers, which we leave to future work.

\lessons{Across all categories, 92.5\% of inferred specifications are classified as latent as the inference agents reported, suggesting that \method\ can recover candidate obligations not explicitly stated in the code comments, tests, or documentation.}

\subsection{Bug-Finding Effectiveness}
\label{subsec:exp:bugfinding}

\RQ{2}{To what extent do violations of inferred specifications recover real later-fixed defects in wolfSSH, compared with an unstructured LLM baseline?}

We evaluate the effectiveness of the specifications \method\ learned in catching bugs. \method\ achieves a recall of $5/5$ ground-truth CVEs and $513$ of $705$ later-fixed defects ($72.8\%$), versus $4/5$ CVEs and $333$ of $705$ ($47.2\%$) for the baseline. \method\ recovers $300$ real defects the baseline misses ($1$ CVE, and $299$ mined later-fixed bugs and upstream-fixed defects), while the baseline finds $119$ that \method\ misses. Of the 710 ground-truth defects including CVEs, 186 are classified as memory-safety bugs. \method\ recovers 151 of 186 memory-safety bugs (81.2\%), compared with 93 (50.0\%) for the baseline. For the remaining 524 non-memory-safety defects, \method\ recovers 367 (70.0\%) versus 244 (46.6\%) for the baseline. Beyond these, \method\ reports $43$ candidate new security bugs and $609$ candidate new non-security bugs, against $16$ and $284$ for the baseline. We will triage these new findings and report to the maintainers.

\lessons{Although \method\ focuses on recovering application-specific specifications beyond universal properties, its inferred specifications also cover memory safety (35.9\%; Table~\ref{tab:specification-kinds}). \method\ achieves higher recall than the baseline across both defect classes, with the largest advantage on memory-safety defects (81.2\% vs.\ 50.0\%).}

\textbf{Model contamination.} To examine potential model memorization, we partition the later-fixed defects by GPT-5.5's reported knowledge cutoff date (December 1, 2025)\footnote{\url{https://developers.openai.com/api/docs/models/gpt-5.5}}, using the dates of their upstream fixes. Among defects fixed before the cutoff, \method\ recovers 81 of 114 (71.1\%), compared with 56 (49.1\%) for the baseline. Among defects fixed after the cutoff, \method\ recovers 432 of 591 (73.1\%), compared with 277 (46.9\%) for the baseline. For the five ground-truth CVEs, before the cutoff \method\ recovers 3 of 3 (100.0\%) versus 2 (66.7\%) for the baseline, and after the cutoff both systems recover 2 of 2 (100.0\%).

\lessons{\method\ maintains a substantial recall advantage over the unstructured baseline in both partitions. In particular, for the 591 defects fixed after the model's knowledge cutoff, \method\ achieves 73.1\% recall compared with 46.9\% for the baseline, suggesting that its improvement is not limited to defects fixed before the cutoff.}

\textbf{The CVE that baseline missed: a state-machine authentication bypass.} CVE-2024-2873 is a critical (CVSS~9.1) server-side authentication bypass. At the pinned $1.4.16$, the inbound-packet dispatcher \varname{DoPacket} performs only length and bounds checks and never tests whether a message is legal in the connection's current handshake state, so a client can send a channel-open request before authenticating and reach \varname{CLIENT\_CHANNEL\_OPEN\_DONE} without \varname{CLIENT\_USERAUTH\_DONE} ever being set; the upstream fix inserts an \varname{IsMessageAllowed(ssh, msg)} filter before the switch that rejects out-of-state messages. \method\ localizes the defect to this unguarded dispatch in $56$ reports; the baseline produces none, though it examines the same code repeatedly, with $46$ reports on the surrounding handshake handlers and five that reference \varname{DoPacket} directly. Every one is a function-local finding (bounds and underflow checks, cursor advances, missing NULL guards in handlers such as \varname{DoIgnore} and \varname{DoDisconnect}), and none localizes the bug to the dispatch entirely. The vulnerability lies not in any one handler but in the \emph{absence} of a guard spanning every message id, visible only by reasoning about the dispatcher as a whole against the intended handshake ordering.

The specification whose violation \method\ reports at the site is a temporal, state-machine property recovered from the accept path: ``Server-only SCP, SFTP, and agent capabilities must remain withheld until the SSH accept state has completed key exchange, user authentication, and channel negotiation for the specific requested capability.'' Against it \varname{DoPacket} is judged to \emph{deviate}, because it dispatches \varname{MSGID\_CHANNEL\_OPEN} and later channel requests without checking \varname{acceptState}/\varname{clientState}, advancing \varname{CLIENT\_CHANNEL\_OPEN\_DONE} before authentication completes. A companion specification states the ordering rule directly, that ``a \varname{DoPacket} handler must not mutate connection, handshake, authentication, channel, or receive-buffer state $\ldots$ until the fields and policy checks required for that packet have succeeded.''

\textbf{The remaining four CVEs that both \method{} and baseline catch.} Two are memory-safety bugs localized to a single function (CVE-2025-15382, CVE-2025-11624). The other two, CVE-2025-11625 and CVE-2025-14942, are authentication state-machine bugs of the same kind as CVE-2024-2873, and their fixes likewise thread new state through several handshake functions. What lets the baseline catch these two but not CVE-2024-2873 is that each still pins to an identifiable handler whose own behavior is deficient, a KEXINIT handler that fails to record the keying side and a DH-reply handler that accepts an out-of-order message, and the baseline lands a function-scoped finding on that handler; CVE-2024-2873 has no individually-wrong handler, only the missing filter spanning the whole dispatch.

\lessons{Inspecting the relevant functions alone is insufficient to detect some logical bugs. Although the baseline examines the dispatcher and its handlers, it misses the authentication bypass because it fails to identify the missing state-dependent guard. \method\ recovers a cross-function temporal specification that makes this violation detectable.}

\textbf{Precision.} Because no finding has yet been triaged by the wolfSSH maintainers, we report precision as measured by the LLM judge, and read it as an estimate rather than a confirmed rate. Of \method's $6{,}000$ candidate findings the judge rates $3{,}862$ as real defects with a precision of $64.4\%$, against the baseline's $993$ of $1{,}260$ ($78.8\%$).

\textbf{Duplicate reports.} The same underlying bug may be identified through different peer groups or inferred specifications, producing duplicate reports. For example, \method\ localizes CVE-2024-2873 to the missing dispatch guard in 56 reports. Although we merge nearly identical peer groups, we do not further deduplicate bug reports. Reports with similar descriptions or code locations do not necessarily share the same root cause, and relying on an LLM to merge them from static evidence alone risks silently discarding distinct, valid findings. The baseline can similarly produce duplicates, as its agents independently analyze different functions. Such duplicates do not inflate dataset recall, which counts distinct ground-truth defects, but can affect our report-level precision estimates. We leave deduplication to future work, where specification-guided dynamic test generation could provide concrete failing executions and traces to help determine whether reports identify the same underlying defect.

\lessons{\method\ recovers 25.5\% more distinct bugs than the naive baseline, but produces more reports with lower LLM-estimated precision. Our manual inspection suggests that overly strong specifications, where requirements valid for one peer are incorrectly generalized to others, can cause false positives. Meanwhile, different peer groups can independently identify the same defect, producing redundant reports.}

\section{Limitations}
\label{sec:limitations}
\method\ studies what context an agent needs to infer latent specifications.  We evaluate the correctness of inferred specifications indirectly using bug finding as a proxy task. A specification that merely restates what the code does enshrines bugs, and can never be violated by it. Therefore detected deviations coinciding with a known upstream fix is evidence that inference recovered \emph{intended} rather than \emph{implemented} behavior. Reported recall and precision rely on LLM-as-a-Judge, and the high-severity CVEs are likely in the model's training data, which restricting network access cannot prevent. Our baseline matches model, effort, code scope, and sandbox policy but not budget, so our results indicate which specifications the agent is able to infer with improved structural context and not efficiency per unit compute. All numbers are a single run on one checkout with one model, without variance. Outputs are candidate natural-language obligations, not executable contracts, and we neither execute nor mechanically verify them. Cost ($704{,}178$ vs.\ $88{,}272$ Copilot AI credits at equal model and effort), runtime, and review burden ($6{,}000$ candidate reports) bound practical utility.

\section{Conclusion}
\label{sec:conclusion}
We present \method, which uses structural peers as evidence for recovering undocumented obligations. Symbolic analysis identifies related program elements, while LLM agents reconcile their behavior with documentation and domain knowledge to infer candidate specifications and assess whether differences reflect defects or legitimate variation. On a fixed checkout of wolfSSH, \method\ recovers all 5 known CVEs and 513 of 705 later-fixed defects (72.8\%), compared with 4 CVEs and 333 defects (47.2\%) for an unstructured LLM baseline. Future work includes leveraging inferred specifications for downstream tasks such as dynamic test generation, specifications formalization for program verification, and code translation. We also plan to enrich peer discovery with guard polarity and interprocedural return-value flow, while reducing the cost of \method.

\bibliographystyle{plainnat}
\bibliography{main}

\appendix

\section{Ground-Truth Dataset Construction and Analysis Scope}
\label{app:datasets}

We construct ground-truth datasets of 5 published CVEs and 705 bugs subsequently fixed upstream that were present in wolfSSH v1.4.16 (commit \texttt{13598c773a741ff3501b30f5f92259d93cbac7e6}). We select this release because it retains the largest overlapping set of qualifying wolfSSH CVEs. We first identify the CVEs, then configure the analysis scope, and finally mine later-fixed bugs within the resulting evaluation scope.

\paragraph{CVE mining.} We collect candidate CVEs from the National Vulnerability Database (NVD), wolfSSH's \texttt{ChangeLog.md}, and upstream fix pull requests referenced by the changelog. We include a CVE if it affects wolfSSH's own source code, has an identifiable official fix on the mainline after the pinned commit, and the vulnerable code is present in v1.4.16. We exclude three candidates: one fixed before the pin, one Windows-specific defect outside the configured parsing scope, and one affecting curl's wolfSSH backend rather than wolfSSH itself. For each included CVE, we inspect the upstream fix and map the vulnerable code to its file, function, and line in the pinned checkout.

\paragraph{Analysis scope.} We analyze wolfSSH's whole repository, excluding tests, examples, and other non-product directories. We combine the default parsing configuration with a feature-enabled configuration covering SFTP/SCP, daemon authentication and configuration, SSH-agent, and certificate handling. Expanding the initial library-focused feature coverage increases the represented analysis surface from 12 to 16 source files. The resulting analysis produces 1,963 structural peer groups, and we verify that all five CVE-affected functions belong to at least one group. For a comparable evaluation, the baseline analyzes the 575 distinct functions represented by these groups across the 16 files.

\paragraph{Later-fixed bug mining.} We examine upstream fixes between the pinned commit and the mainline commit at the time of mining (\texttt{28bf47d2a0a0226656eeb4e3a75d9dae38730e83}). We use LLM agents to inspect fix diffs and trace affected code back to the pinned version. A bug is considered in scope only if it was already present at the pin and affects one of the 575 functions analyzed by the baseline. We exclude defects introduced after the pin and those already covered by the CVE dataset.

\section{Examples of Inferred Specification Categories}
\label{app:spec-examples}

We provide representative examples of the specifications inferred by \method\ from wolfSSH, organized according to the categories used in RQ1 (Section~\ref{subsec:exp:specs}). All examples were recovered during the evaluated wolfSSH run.

\paragraph{Function contracts.} Function contracts constrain the behavior of an operation at a call or return boundary, make up $32.2\%$ of the specifications. The largest category of inferred function specifications are preconditions with $19.4\%$. \textbf{Preconditions} constrain the input state in which an operation may execute, for example, \emph{``A channel data sender must enforce the found channel's peer flow-control limits before queuing payload bytes.''}. The second most largest subcategory are \textbf{postconditions}, which constrain the state or result after an operation, such as \emph{``A channel read must not report bytes as successfully read when the channel-window update operation failed.''}. \textbf{Frame/effect conditions} constrain what an operation may modify: \emph{``The attribute-presence flags in an SFTP SETSTAT request must completely determine which attribute bytes are consumed and which target-file metadata may be changed.''} \textbf{Ownership-transfer contracts} describe how resources change ownership: \emph{``Replacing an SFTP session's stored default path must not leak or lose the previously allocated default-path string.''}

\paragraph{State invariants.} This set makes up $12.7\%$ of the total. State invariants constrain properties of program states. Its subcategories include \textbf{representation invariants} that require fields representing the same logical state to remain coherent, for example, \emph{``The serialized SFTP NAME response must describe exactly the entries and fields actually written to the output buffer.''} \textbf{Relational invariants} connect distinct pieces of state: \emph{``A channel-open confirmation must describe the same accepted channel state that the handler stored for the new channel.''} \textbf{Ownership invariants} require related resources to retain consistent ownership: \emph{``All dynamically allocated state owned by each \texttt{WOLFSSHD\_CONFIG} list node should be released exactly once when that node is replaced or freed.''}

\paragraph{Temporal protocols.} Temporal protocols constrain relationships between events or operations over time. This category is the largest and makes up $55.1\%$ of the total. This is expected of specification inference on wolfSSH, since the core implementation concerns the order and persistence of handshake and authentication events. \textbf{Precedence specifications} require one event to occur before another, as in \emph{``The daemon must drop from its startup privileges before any accepted remote session is processed.''} \textbf{Response specifications} require a later action following an event: \emph{``A receiver of \texttt{MSGID\_CHANNEL\_CLOSE} for an active channel must transmit the channel-close response required by the SSH channel protocol before deleting the channel state.''} \textbf{State-persistence specifications} govern what may survive across events: \emph{``The session identifier must remain the first successful exchange hash and be used unchanged for later traffic-key derivations.''} \textbf{Multi-stage protocols} constrain an entire sequence: \emph{``The SFTP mkdir state machine must only advance to the next protocol state after each packet-construction, send, receive, and status-parsing operation has succeeded.''}

\end{document}